\documentclass[conference]{IEEEtran}
\IEEEoverridecommandlockouts
\usepackage{cite}
\usepackage{amsmath,amssymb,amsfonts}
\usepackage{amsthm}
\newtheorem{theorem}{Theorem}
\newtheorem{proposition}{Proposition}
\newtheorem{assumption}{Assumption}
\usepackage{algorithmic,algorithm}
\usepackage{booktabs}
\usepackage{xurl}
\usepackage{hyperref}
\usepackage{graphicx}

\hypersetup{hidelinks}
\newcommand{\vv}{\mathbf{v}}
\newcommand{\E}{\mathbb{E}}
\newcommand{\R}{\mathbb{R}}
\newcommand{\x}{\mathbf{x}}
\newcommand{\y}{\mathbf{y}}
\newcommand{\z}{\mathbf{z}}
\newcommand{\m}{\mathbf{m}}
\newcommand{\s}{\mathbf{s}}
\newcommand{\rv}{\mathbf{r}}
\newcommand{\Sig}{\boldsymbol{\Sigma}}
\newcommand{\norm}[1]{\lVert #1 \rVert}

\renewcommand{\paragraph}[1]{\par\smallskip\noindent\textbf{#1}\ \ignorespaces}

\begin{document}

\title{Feature Selection for Trajectory Inference}

\newcommand{\authblock}[4]{%
	\begin{tabular}[t]{@{}c@{}}
		{\normalfont\sublargesize #1}\\[0.35ex]
		{\normalfont\normalsize \textit{#2}}\\
		{\normalfont\normalsize #3}\\
		{\normalfont\normalsize #4}
	\end{tabular}}

\author{%
	\authblock{Jing Wang}{National Library of Medicine}{Bethesda, MD, USA}{jing.wang20@nih.gov}\hspace{2.2em}%
	\authblock{Jie Shen}{Stevens Institute of Technology}{Hoboken, NJ, USA}{jieshen.sjtu@gmail.com}\hspace{2.2em}%
	\authblock{Sayantan Kumar}{National Library of Medicine}{Bethesda, MD, USA}{sayantan.kumar@nih.gov}\\[2.5ex]
	\authblock{Misaki Matsuura}{Case Western Reserve University}{Cleveland, OH, USA}{misaki.matsuura@nih.gov}\hspace{2.2em}%
	\authblock{Jeremy C. Weiss}{National Library of Medicine}{Bethesda, MD, USA}{jeremy.weiss@nih.gov}%
\thanks{This is the author-accepted version of a paper accepted at the 2026 IEEE International Conference on Data Mining (ICDM 2026). Copyright may be transferred without notice, after which this version may no longer be accessible.}%
\thanks{Code: \url{https://github.com/JingWang-RU/ICDM2026_Feature-Selection-for-Trajectory-Inference}}%
}

\maketitle

\begin{abstract}
Many high-stakes prediction problems produce an output that is not a single number but a trajectory, such as the recovery curve of a patient, the movement of the stock market, or the progression of the solar cycle. The measured features arrive in groups, are noisy, and contain only a few signals that actually drive the trajectory. To this end, we propose TRACE (TRajectory-Aligned Coupled Encoder), which selects the discriminative feature groups that recover the entire correlated response. Our pipeline consists of a teacher network that encodes the trajectory, a group-sparse student network that selects and encodes feature groups, and a shared decoder that recovers the full curve. To capture cross-visit dependence we use a covariance-weighted loss, together with a cross-fitted AIPW target for missing data. To our knowledge, this is the first method to make group selection against a correlated trajectory both provable and missingness-aware. We prove a finite-sample budget-oracle excess-risk bound, a deterministic alignment-to-reconstruction bound, and a population double-robustness guarantee for the group-selection objective under a fixed affine teacher. Experiments on simulations, a real-world Long COVID cohort, and the sunspot benchmark emphasize both the value of group-structured trajectory selection and the evaluation design of TRACE. Code is available at \url{https://github.com/JingWang-RU/ICDM2026_Feature-Selection-for-Trajectory-Inference}.
\end{abstract}

\begin{IEEEkeywords}
group feature selection, longitudinal outcomes, vector-valued regression, target embedding, missing data, doubly robust estimation, long COVID, sunspot
\end{IEEEkeywords}

\section{Introduction}
\label{sec:intro}
Many prediction problems expect output as a trajectory (i.e. sequence) rather than a scalar. Examples include symptom severity over follow-up visits, a biomarker measured repeatedly after treatment, and a future time-series horizon. In these settings, baseline predictors are often collected in meaningful groups such as demographics, comorbidities, medications, and wearable-derived measurements. The scientific objective is to identify a compact set of groups that retains information about the entire response curve.
\begin{figure*}[t]
	\centering
	\includegraphics[width=0.98\textwidth]{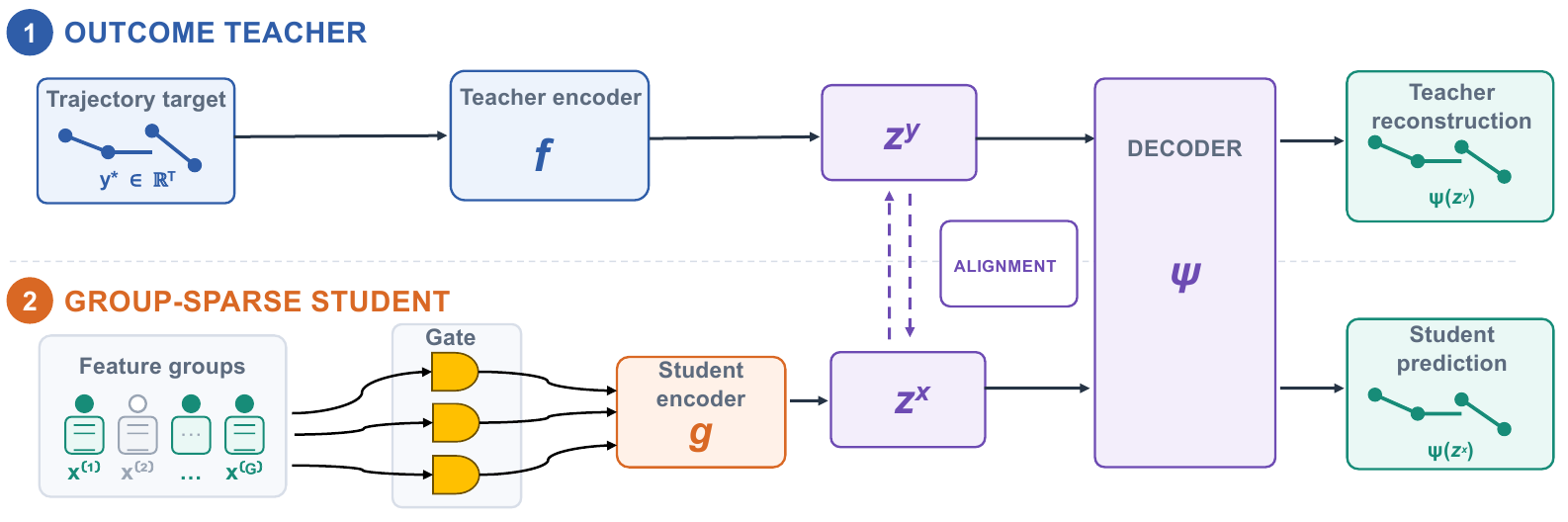}
 \caption{\textbf{TRACE in one diagram.} During training, an outcome-side
			teacher $f$ encodes the observed trajectory into a code
			$\z^y$ (frozen after Stage~1). A group-gated student $g$ applies one
			stochastic gate per covariate group to $\x^{(1)},\ldots,\x^{(G)}$, fuses the
			active groups into a code $\z^x$, and is trained to (i)~match the teacher code
			($\z^x\!\approx\!\z^y$) and (ii)~reconstruct the trajectory through the
			\emph{shared} decoder $\psi$. At deployment only the student and
			decoder are used, on baseline covariates alone: $\widehat h(\x)=\psi(g(\x))$.}
	\label{fig:overview}
\end{figure*}
Formally, consider that subject $i$ has baseline covariates $\x_i\in\R^p$, partitioned into $G$ prespecified groups, and a response trajectory $\y_i=(y_{i1},\ldots,y_{iT})^\top\in\R^T$ observed at $T$ planned times. A binary mask records which visits are observed. Given a group budget $B\le G$, we seek a support $S\subseteq[G]$ with $|S|\le B$ and a predictor that uses only $\x_i^{(S)}$ to recover the level and shape of $\y_i$. We call this task \emph{feature selection for trajectory inference}. The term is related to, but distinct from, single-cell trajectory inference where the trajectory is typically a latent ordering estimated from snapshot data. In our setting, the trajectory is observed and the problem is supervised \cite{saelens2019tisurvey,ranek2024delve}.

Classical feature selection methods, such as  
greedy (forward/backward
\cite{zhang2011foba,tropp2007omp}), filter, and embedded methods
\cite{yuan2006grouplasso,simon2013sgl,balin2019cae,lemhadri2021lassonet}, sparse and group-sparse methods \cite{zhang2011foba}, and online feature selection methods \cite{he2021online,wang2018provable,wang2013healthonline,wang2013ogfsijcai,wang2015ogfsstructure,yu2020causality}, do not address this setting: their target is a \emph{single} number $y_i\in\R$, and they jointly pursue \emph{feature selection} and \emph{estimation accuracy} for the scalar alone. Multivariate-response extensions model several outcomes jointly \cite{yuan2006grouplasso,obozinski2010joint,rothman2010mrce,chen2012srrr}. The present setting combines three requirements that are not usually handled together in a single group-selection pipeline, as described below.

\textbf{Correlated trajectory coordinates.}
The response coordinates are repeated measurements on the same subject and can be strongly dependent. In a Long COVID cohort study \cite{recoverwomen2026}, for example, correlations of the post-acute sequelae of SARS-CoV-2 infection (PASC) research index \cite{horwitz2023researching,thaweethai2023} across visits are approximately $0.83$--$0.91$ (Section~\ref{sec:exp:recover}). A covariance-weighted loss can use this dependence rather than treating the visits as unrelated tasks; under a correctly specified covariance, generalized least squares is the classical efficiency-motivated construction \cite{zellner1962sur,rothman2010mrce}.

\textbf{Separation of target representation and feature selection.}
Modern time-series architectures place temporal structure in a representation of the series itself \cite{das2024timesfm,ansari2024chronos}. In our problem, however, no response value is available at deployment: the predictor must use baseline covariates alone. We therefore use the observed trajectory only during training, through an outcome-side teacher that defines a fixed target representation, and place group selection on the covariate side. This follows the target-embedding principle that an intermediate representation should be both predictable from features and informative about a high-dimensional target \cite{jarrett2020tea}.

\textbf{Absent follow-up.}
Visit completion may depend on observed baseline variables and prior
measurements. We assume missing at random (MAR), meaning that visit
observation is conditionally independent of the unobserved outcome given
the observed history, and overlap, meaning that the probability of observing
a visit is bounded away from zero. Under these conditions, we construct
cross-fitted augmented inverse-probability-weighted (AIPW) pseudo-outcomes.

\paragraph{TRACE.}
We address these requirements with TRACE (\emph{TRajectory-Aligned Coupled Encoder} as shown in Figure \ref{fig:overview}). Stage~1 trains an outcome encoder $f$ and decoder $\psi$ to represent and reconstruct the trajectory. Stage~2 freezes both networks, applies one stochastic gate to each covariate group, and trains a covariate encoder $g$ to match the teacher code and reconstruct the trajectory through the same decoder. The shared decoder makes the alignment operational: a student code is useful only insofar as it decodes to the target trajectory. The trajectory loss is weighted by a positive-definite working covariance, and the missing-follow-up extension replaces the complete trajectory with a cross-fitted AIPW pseudo-trajectory.

\paragraph{Main Contributions.}
\begin{enumerate}
	
	\item  TRACE couples an outcome-side trajectory teacher, group-level stochastic gates, group-specific covariate encoders, and a shared decoder. We specify every input, mask, transformation, and training objective, and we use only training-fold normalization constants so that prediction does not depend on unavailable outcomes.
	\item We prove a conditional-mean characterization of the fixed teacher target (Proposition~\ref{prop:conditional}), a finite-sample conditional budget-oracle excess-risk bound for the fixed Stage-2 target under sample separation and bounded-complexity assumptions (Theorem~\ref{thm:oracle}), a deterministic alignment-to-recovery bound (Theorem~\ref{thm:align}), and population double robustness of the Stage-2 objective for a fixed affine teacher (Proposition~\ref{prop:dr}).
	\item We evaluate support recovery and trajectory prediction on simulated data, a controlled-access Long COVID cohort \cite{recoverwomen2026}, and a public yearly sunspot benchmark using nested evaluation and matched downstream cardinalities.
\end{enumerate}

\section{Related Work}
\label{sec:rel}

We review four lines of work most closely related to TRACE.

Single-cell trajectory-inference methods estimate a latent pseudotime or branching structure from cross-sectional measurements \cite{trapnell2014monocle,saelens2019tisurvey}. Feature-selection methods such as DELVE identify variables or modules that preserve that latent organization \cite{ranek2024delve}. TRACE instead assumes that the response trajectory is observed at planned times and selects baseline feature groups for supervised prediction.

Classical subset selection and greedy procedures, including orthogonal matching pursuit and forward--backward selection, approximate sparse empirical-risk objectives \cite{tropp2007omp,zhang2011foba}. Group lasso and sparse-group penalties encode prespecified feature blocks \cite{yuan2006grouplasso,simon2013sgl}. For vector-valued responses, joint sparsity, multivariate regression with covariance estimation (MRCE), and sparse reduced-rank regression explicitly share information across outcomes \cite{obozinski2010joint,rothman2010mrce,chen2012srrr}. Longitudinal sparse models additionally use penalized generalized estimating equations, the convex fused sparse group lasso (cFSGL), or longitudinal lasso formulations \cite{zhou2012cfsgl,xu2015longlasso}. These methods form the main comparison set because they address group sparsity, multivariate responses, or longitudinal structure. TRACE differs in using a learned trajectory representation and a nonlinear group-gated predictor, while retaining a covariance-weighted trajectory loss.

Deep feature selectors replace discrete subset search with continuous or stochastic gates. Concrete Autoencoders, LassoNet, and stochastic gates are representative global selectors \cite{balin2019cae,lemhadri2021lassonet,yamada2020stg}; L2X and INVASE instead emphasize instance-specific explanations \cite{chen2018l2x,yoon2019invase}. Target-Embedding Autoencoders learn a target encoder, a feature-to-code predictor, and a target decoder for high-dimensional supervised outputs \cite{jarrett2020tea}. TRACE builds on this target-embedding structure but makes a budgeted \emph{group support} the primary output, uses a working covariance in the trajectory loss, and adds a missing-outcome construction.

Time-series foundation models make their design choices explicit through input scaling or tokenization, temporal attention, output layers, and a forecasting loss \cite{das2024timesfm,ansari2024chronos}. TRACE adopts this component-wise presentation but not the forecasting setup: its teacher encodes a short outcome trajectory only during training, whereas its deployed predictor receives baseline covariates. Because subject-specific target scaling would be unavailable at deployment, TRACE uses normalization constants estimated from the training fold rather than a scale computed from the subject's response.

A flexible nonlinear autoencoder does not identify unique latent coordinates without additional structure \cite{locatello2019disentanglement,khemakhem2020nonlinearica}. TRACE therefore treats the frozen numerical teacher code as an optimization target and makes claims about decoded prediction, not about recovery of a data-generating latent variable. For incomplete outcomes, AIPW estimators combine an outcome regression and an observation-probability model and are consistent when either nuisance component is correct \cite{robins1994estimation,bang2005doublyrobust}; cross-fitting is commonly used to reduce own-observation bias in flexible nuisance estimation \cite{chernozhukov2018dml}. Our double-robustness result concerns the Stage-2 population objective for
a fixed affine teacher and decoder.

\section{Problem Setup}
\label{sec:setup}

\paragraph{Notation.}
Bold lowercase letters denote vectors and bold uppercase letters denote matrices. For a vector $\vv$, $\vv^\top$ is its transpose, $\norm{\vv}_2$ is its Euclidean norm, and $\norm{\vv}_0$ is its number of nonzero entries. For a positive-definite matrix $\mathbf M$, define $\norm{\vv}_{\mathbf M}^2=\vv^\top\mathbf M\vv$. The symbol $\odot$ denotes elementwise multiplication, and $[q]=\{1,\ldots,q\}$. A symbol without a parameter subscript denotes a network as a function; a hatted parameter subscript denotes the fitted, frozen network.

We consider $n$ subjects. Subject $i$ has baseline covariates $\x_i\in\R^p$, planned visit times $\mathbf t_i=(t_{i1},\ldots,t_{iT})^\top$, an observation mask $\rv_i=(r_{i1},\ldots,r_{iT})^\top\in\{0,1\}^T$, and a complete-data response $\y_i=(y_{i1},\ldots,y_{iT})^\top\in\R^T$; the coordinate $y_{it}$ is observed only when $r_{it}=1$. The covariate vector is partitioned into $G$ prespecified groups,
\[
\begin{aligned}
	\x_i
	&=\big((\x_i^{(1)})^\top,\ldots,(\x_i^{(G)})^\top\big)^\top,\\
	\x_i^{(g)}&\in\R^{d_g},
	\qquad
	p=\sum_{g=1}^G d_g.
\end{aligned}
\]
For $S\subseteq[G]$, $\x_i^{(S)}$ denotes the concatenation of the groups indexed by $S$, and $\mathbf 1_S\in\{0,1\}^G$ denotes the corresponding support indicator. When covariate-missingness indicators are appended, they remain attached to their parent group; for notational simplicity, the augmented vector and its dimension are still denoted by $\x_i^{(g)}$ and $d_g$.

Let $\Sig\succ0$ denote the population working covariance that defines the
target trajectory risk, and let $\widehat\Sig\succ0$ be its regularized
estimate computed from training data only. For any weighting matrix
$\mathbf V\succ0$, define the generalized least-squares loss
\begin{equation}
	\ell_{\mathbf V}(\y,\widehat\y)
	=
	\norm{\y-\widehat\y}_{\mathbf V^{-1}}^2.
	\label{eq:gls-loss}
\end{equation}
We use $\ell_{\Sig}$ to define the population risk and
$\ell_{\widehat\Sig}$ in the empirical training objectives. When $\Sig$
equals the trajectory-residual covariance, the weighting is motivated by
GLS efficiency; any fixed positive-definite $\mathbf V$ defines a
well-posed quadratic loss.

\paragraph{Budgeted group selection.}
Let $\mathcal H$ be a prespecified class of measurable trajectory predictors $
h(\cdot):\mathbb R^p\rightarrow\mathbb R^T$.
The formulation is architecture-agnostic; Sec.~\ref{sec:method} later
instantiates $\mathcal H$ using the TRACE student and shared decoder.

Let $
\mathbf u=(u_1,\ldots,u_G)^\top\in\{0,1\}^G$
denote a binary group-selection vector, and define the corresponding
feature mask
\[
\m(\mathbf u)
=
\left(
u_1\mathbf 1_{d_1}^\top,\ldots,
u_G\mathbf 1_{d_G}^\top
\right)^\top
\in\{0,1\}^p.
\]
For complete trajectories, the empirical optimization problem is
\begin{equation}
	\begin{aligned}
		\min_{h\in\mathcal H,\,\mathbf u\in\{0,1\}^G}
		&\quad
		\frac1n\sum_{i=1}^n
		\ell_{\widehat\Sig}\!\left(
		\y_i,
		h\!\left(\m(\mathbf u)\odot\x_i\right)
		\right)\\
		\text{s.t.}
		&\quad
		\norm{\mathbf u}_0\le B,
	\end{aligned}
	\label{eq:l0}
\end{equation}
where $B\le G$ is the group budget. When outcomes are incomplete,
Eq.~\eqref{eq:l0} remains the complete-data target; the AIPW construction
in Sec.~\ref{sec:missing} provides the corresponding pseudo-outcome.
Define the population trajectory risk
\begin{equation}
	\mathcal R_{\Sig}(h)
	=
	\E\!\left[
	\ell_{\Sig}\!\left(\y,h(\x)\right)
	\right].
	\label{eq:population-risk}
\end{equation}
The budgeted oracle risk is
\begin{equation}
	\mathcal R_B^\star
	=
	\inf_{\substack{S\subseteq[G]\\ |S|\le B}}
	\ \inf_{h\in\mathcal H_S}
	\mathcal R_{\Sig}(h).
	\label{eq:oracle-risk}
\end{equation}
Our statistical goal is to construct a selected support $\widehat S$ and
a fitted predictor $\widehat h_{\widehat S}\in\mathcal H_{\widehat S}$
such that
\begin{equation}
	\mathcal R_{\Sig}(\widehat h_{\widehat S})
	\le
	\mathcal R_B^\star+\varepsilon_n,
	\qquad
	|\widehat S|\le B,
	\label{eq:oracle}
\end{equation}
where $\varepsilon_n\ge0$ denotes the excess risk relative to the best
predictor using at most $B$ groups.

\paragraph{Small-versus-full comparison.}
For a fixed support $S$, let $\widehat h_S$ denote the predictor obtained
by applying the same fitting and refitting procedure with only the groups
in $S$. We define
\begin{equation}
	\widehat h_{\mathrm{full}}
	:=
	\widehat h_{[G]}
	\in\mathcal H_{[G]}
\end{equation}
as the corresponding predictor fitted with all $G$ groups active. We compare the selected predictor with
the full predictor through the population risk gap
\begin{equation}
	\Delta_{\mathrm{full}}
	:=
	\mathcal R_{\Sig}(\widehat h_{\widehat S})
	-
	\mathcal R_{\Sig}(\widehat h_{\mathrm{full}}),
	\qquad
	|\widehat S|\le B.
	\label{eq:small-full}
\end{equation}
A value $\Delta_{\mathrm{full}}\le0$ indicates that the budgeted predictor
matches or improves on the full predictor, whereas
$\Delta_{\mathrm{full}}>0$ quantifies the additional risk associated with
the group restriction. Restricting the predictor may reduce estimation
error, but it may also exclude predictive groups.
\section{Method}
\label{sec:method}

We first state the architectural design and then define each component of the teacher and student. By default, we consider that a complete trajectory is observed, and then we discuss how to extend the framework to  missing follow-up data.

\subsection{Architecture}
\label{sec:overview}
Let $\y_i^\star$ be the trajectory used for training: $\y_i^\star=\y_i$ for complete follow-up and $\y_i^\star=\widetilde\y_i$ for the AIPW extension in Section~\ref{sec:missing}. Both encoders map to a common space $\R^k$:
\begin{equation}
	\begin{aligned}
		\z_i^y
		&=f_\phi(\y_i^\star,\rv_i,\mathbf t_i),
		&\widehat\y_i^{\mathrm{teach}}
		&=\psi_\xi(\z_i^y),\\
		\z_i^x(\s)
		&=g_\theta(\x_i,\s),
		&\widehat\y_i^{\mathrm{stu}}(\s)
		&=\psi_\xi(\z_i^x(\s)).
	\end{aligned}
	\label{eq:architecture}
\end{equation}
The covariance matrix $\widehat\Sig$ will be estimated and regularized once per training fold and is then held fixed in both stages.

The teacher is allowed to use the trajectory, visit times, and observation mask, but only during training. At deployment, prediction uses $\x$ alone through the student and frozen decoder.

Each prespecified covariate group has one gate. A zero gate removes that group's representation before information is combined across groups, which makes the reported support global and group structured.

\paragraph{Shared decoder.}
The teacher and student use the same decoder. Consequently, latent alignment is tied to a concrete prediction task: nearby codes must produce nearby trajectories when the decoder is stable. 

\subsection{Stage 1: trajectory teacher}
\label{sec:teacher}

For each visit $t$, let $a_t$ and $b_t>0$ be location and scale constants estimated from the training phase. Define $\bar y_{it}^\star=(y_{it}^\star-a_t)/b_t$. For subject $i$ and visit $t$, the teacher forms the token
\begin{equation}
	\mathbf u_{it}
	=
	\mathbf W_{\mathrm{tok}}
	\big[\,\bar y_{it}^\star\ \|\ r_{it}\ \|\ \gamma(t_{it})\,\big]
	+\mathbf b_{\mathrm{tok}}+\mathbf p_t,
	\label{eq:token}
\end{equation}
where $\gamma(t_{it})\in\R^{d_t}$ is a fixed sinusoidal embedding of the visit time, $\mathbf W_{\mathrm{tok}}\in\R^{d_m\times(d_t+2)}$, and $\mathbf b_{\mathrm{tok}},\mathbf p_t\in\R^{d_m}$; $\|$ denotes concatenation. The original observation indicator $r_{it}$ allows the teacher to distinguish a directly observed outcome from an AIPW-completed coordinate.

Let $\mathbf q_i\in\{0,1\}^T$ denote the visibility mask presented to the teacher. Before optional denoising corruption, $q_{it}=1$ for every coordinate of the training target $\y_i^\star$; corruption may hide one coordinate. For complete follow-up, all $r_{it}=1$; for an AIPW-completed target, $r_{it}$ still records whether the coordinate was directly observed. A masked multi-head self-attention (MHSA) block processes only tokens with $q_{it}=1$:
\begin{equation}
	\begin{aligned}
		\mathbf H_i
		&=\operatorname{MHSA}(\mathbf U_i;\mathbf q_i),\\
		\z_i^y
		&=\mathbf W_f
		\left(
		\frac{\sum_{t=1}^T q_{it}\mathbf H_{it}}
		{\max\{1,\sum_{t=1}^T q_{it}\}}
		\right)+\mathbf b_f,
	\end{aligned}
	\label{eq:teacher-enc}
\end{equation}
where $\mathbf U_i,\mathbf H_i\in\R^{T\times d_m}$ and $\mathbf W_f\in\R^{k\times d_m}$. The corruption leaves at least one available coordinate visible; if only one coordinate is available, no coordinate is removed.

\paragraph{Decoder and Stage-1 objective.}
The decoder $\psi_\xi:\R^k\to\R^T$ is a small multilayer perceptron (MLP) whose output is transformed back to the original visit scales using the fixed $(a_t,b_t)$ values. The teacher and decoder minimize
\begin{equation}
	\begin{aligned}
		(\widehat\phi,\widehat\xi)
		=\arg\min_{\phi,\xi}\quad
		&\frac1n\sum_{i=1}^n\E_{\mathcal C}
		\Big[
		\ell_{\widehat\Sig}\big(
		\y_i^\star,
		\psi_\xi(f_\phi(\mathcal C_i))
		\big)
		\Big]\\
		&+\nu\mathcal R_0(\phi,\xi),
	\end{aligned}
	\label{eq:teacher}
\end{equation}
where $\mathcal C_i=\mathcal C(\y_i^\star,\rv_i,\mathbf t_i)$ denotes the corrupted teacher input and $\mathcal R_0$ is a capacity-control penalty such as weight decay. After Stage~1, $f_{\widehat\phi}$ and $\psi_{\widehat\xi}$ are frozen and
\[
\z_i^y=f_{\widehat\phi}(\y_i^\star,\rv_i,\mathbf t_i)
\]
is treated as a fixed numerical target for Stage~2. Freezing prevents joint teacher--student collapse; it does not make the latent coordinates identifiable.

\subsection{Stage 2: group-gated covariate student}
\label{sec:student}

Following the Stochastic Gates (STG) construction \cite{yamada2020stg}, group $g$ has parameter $\alpha_g$ and a reparameterized gate
\begin{equation}
	\begin{aligned}
		s_g
		&:=\operatorname{clip}_{[0,1]}(\alpha_g+\epsilon_g),
		\qquad
		\epsilon_g\sim\mathcal N(0,\sigma_s^2),\\
		\rho_g(\alpha_g)
		&:=\Pr(s_g>0)=\Phi(\alpha_g/\sigma_s),
	\end{aligned}
	\label{eq:stg}
\end{equation}
where $\sigma_s$ is fixed, and $\Phi$ is the standard-normal cumulative distribution function (CDF). Let $q_{\boldsymbol\alpha}$ denote the resulting joint gate distribution. All variables in a prespecified group share the same gate.

Let $e_g:\R^{d_g}\to\R^{d_h}$ be a small group-specific MLP. The student is given by
\begin{equation}
	\z_i^x(\s)
	=
	\mathbf W_{\mathrm{fus}}\sum_{g=1}^G s_g e_g(\x_i^{(g)})+\mathbf b_{\mathrm{fus}},
	\label{eq:student-enc}
\end{equation}
where $e_g(\x_i^{(g)})\in\R^{d_h}$, $\mathbf W_{\mathrm{fus}}\in\R^{k\times d_h}$, and $\mathbf b_{\mathrm{fus}}\in\R^k$.
A zero gate removes the entire group representation before cross-group fusion.

With $f_{\widehat\phi}$ and $\psi_{\widehat\xi}$ fixed, the student and gate parameters solve
\begin{align}
	\min_{\theta,\boldsymbol\alpha}
	\frac1n\sum_{i=1}^n
	\E_{\s\sim q_{\boldsymbol\alpha}}
	\Big[
	&\underbrace{\ell_{\widehat\Sig}\!\left(
		\y_i^\star,
		\psi_{\widehat\xi}(\z_i^x(\s))
		\right)}_{\text{trajectory recovery}}
	\nonumber\\[-1mm]
	&+\beta\underbrace{\norm{\z_i^x(\s)-\operatorname{sg}(\z_i^y)}_2^2}_{\text{teacher--student alignment}}
	\Big]
	+\lambda\Omega(\boldsymbol\alpha),
	\label{eq:student}
\end{align}
where $\operatorname{sg}$ is the stop-gradient operator and
\begin{equation}
	\Omega(\boldsymbol\alpha)
	:=
	\sum_{g=1}^G w_g\rho_g(\alpha_g),
	\qquad w_g>0.
	\label{eq:sparsity}
\end{equation}
For $w_g=1$, $\Omega$ is the expected number of active groups under the stochastic gates. To study unequal group sizes, we also use
\begin{equation}
	w_g(\kappa_w)=\left(\frac{d_g}{\operatorname{median}_{j\in[G]}d_j}\right)^{\kappa_w},
	\qquad \kappa_w\ge0,
	\label{eq:group-weight}
\end{equation}
where $\kappa_w=0$ gives uniform group cost, $\kappa_w=1/2$ gives square-root size weighting, and $\kappa_w=1$ gives size-linear cost. The recovery term directly optimizes the trajectory risk, the alignment term distills the fixed target code, and the sparsity term approximates the group budget in Eq.~\eqref{eq:l0}. In practice, the gate expectation is estimated by Monte Carlo samples from the reparameterized gates.

\paragraph{Support extraction and refit.}
After fitting, let $\widehat\rho_g=\Phi(\widehat\alpha_g/\sigma_s)$. For a requested budget $B$, TRACE sets
\begin{equation}
	\widehat S
	=
	\operatorname{TopB}\{\widehat\rho_1,\ldots,\widehat\rho_G\},
	\label{eq:support}
\end{equation}
with deterministic tie-breaking; thus $|\widehat S|=B$ when $1\le B\le G$. It then fixes the binary mask $\mathbf 1_{\widehat S}$ and refits the student using the recovery and alignment terms in Eq.~\eqref{eq:student}, without the stochastic-gate penalty. The reported predictor is
\begin{equation}
	\widehat h_{\widehat S}(\x)
	=
	\psi_{\widehat\xi}\!\left(
	g_{\widehat\theta_{\widehat S}}(\x,\mathbf 1_{\widehat S})
	\right).
	\label{eq:trace-predictor}
\end{equation}
At inference, Eq.~\eqref{eq:trace-predictor} uses only the selected covariate groups and fixed training-fold preprocessing constants. For the analysis below, TRACE instantiates the abstract fixed-support class from Section~\ref{sec:setup} as
\[
\mathcal H_S
=
\left\{
\x\mapsto\psi_{\widehat\xi}\!\left(g_\theta(\x,\mathbf 1_S)\right):
\theta\in\Theta_S
\right\},
\]
and the budgeted union
\begin{equation}
	\mathcal H_B
	=
	\bigcup_{\substack{S\subseteq[G]\\ |S|\le B}}\mathcal H_S.
	\label{eq:nonlinear-class}
\end{equation}
The fixed-mask refit in Eq.~\eqref{eq:trace-predictor} belongs to $\mathcal H_B$.

\subsection{Extension: missing follow-up data}
\label{sec:missing}
Let $\mathcal H_{it}$ be the observed history available before assessing visit $t$. Define
\[
\mu_t^\star(\mathcal H_{it})=\E[y_{it}\mid\mathcal H_{it}],
\qquad
\pi_t^\star(\mathcal H_{it})=\Pr(r_{it}=1\mid\mathcal H_{it}).
\]
On subject-disjoint folds, estimate $\widehat\mu_t$ and $\widehat\pi_t$, and clip the estimated propensity below at $\eta>0$. The cross-fitted AIPW pseudo-outcome is
\begin{equation}
	\widetilde y_{it}
	=
	\widehat\mu_t(\mathcal H_{it})
	+
	\frac{r_{it}}{\widehat\pi_t(\mathcal H_{it})}
	\left(y_{it}-\widehat\mu_t(\mathcal H_{it})\right).
	\label{eq:aipw}
\end{equation}
The residual term is defined as zero when $r_{it}=0$. Consequently, an unobserved visit receives the outcome-model prediction, whereas an observed visit receives an inverse-probability augmentation and is not generally equal to the raw outcome. Let $\widetilde\y_i=(\widetilde y_{i1},\ldots,\widetilde y_{iT})^\top$ and set $\y_i^\star=\widetilde\y_i$ in Eqs.~\eqref{eq:teacher} and \eqref{eq:student}.

Under MAR and overlap (Assumption~\ref{a:mar}), Eq.~\eqref{eq:aipw} has the correct conditional mean when either the outcome-regression model or the observation model is correctly specified \cite{robins1994estimation,bang2005doublyrobust,chernozhukov2018dml}. Proposition~\ref{prop:dr} then shows that, for the fixed affine teacher and decoder in its statement, replacing the complete outcome by the AIPW pseudo-outcome preserves the minimizers of the Stage-2 population objective.

\subsection{Optimization and complexity}
For $E_1$ teacher-training epochs and $E_2$ student-training epochs, the attention teacher has leading attention cost $O(E_1 nT^2d_m)$ plus the feed-forward cost of its MLP blocks; this is modest for the short trajectories considered here. The group student has leading first-layer cost $O(E_2 n\sum_g d_g d_h)$, and top-$B$ support extraction costs $O(G\log B)$. These expressions describe arithmetic scaling, not statistical sample complexity. Algorithm~\ref{alg:trace} summarizes the complete training and refitting procedure.

\begin{algorithm}[t]
	\caption{TRACE (Trajectory-Aligned Coupled Encoder)}
	\label{alg:trace}
	\begin{algorithmic}[1]
		\REQUIRE Grouped covariates $\{\x_i\}$; trajectories $\{\y_i\}$; times $\{\mathbf t_i\}$; masks $\{\rv_i\}$; code width $k$; budget $B$; weights $\nu,\beta,\lambda$; cross-fitting folds $K$
		\STATE Fit all preprocessing constants within the current training fold.
		\STATE Set $\y_i^\star\leftarrow\y_i$ for complete follow-up.
		\IF{the missing-follow-up extension is used}
		\STATE Cross-fit $(\widehat\mu_t,\widehat\pi_t)$ on subject-disjoint folds and clip $\widehat\pi_t\ge\eta$.
		\STATE Set $\y_i^\star\leftarrow\widetilde\y_i$ using Eq.~\eqref{eq:aipw}.
		\ENDIF
		\STATE Estimate and regularize the working covariance $\widehat\Sig\succ0$ using training data only.
		\STATE Fit $f_{\widehat\phi}$ and $\psi_{\widehat\xi}$ by Eq.~\eqref{eq:teacher}; then freeze both networks.
		\STATE Compute $\z_i^y=f_{\widehat\phi}(\y_i^\star,\rv_i,\mathbf t_i)$.
		\STATE Fit $g_{\widehat\theta}$ and $\widehat{\boldsymbol\alpha}$ by Eq.~\eqref{eq:student}.
		\STATE Set $\widehat S\leftarrow\operatorname{TopB}\{\rho_g(\widehat\alpha_g)\}_{g=1}^G$.
		\STATE Refit the student with mask $\mathbf 1_{\widehat S}$ fixed and return Eq.~\eqref{eq:trace-predictor}.
		\ENSURE Support $\widehat S$ and predictor $\widehat h_{\widehat S}\in\mathcal H_B$
	\end{algorithmic}
\end{algorithm}

\section{Theoretical Analysis}
\label{sec:theory}

We discuss guarantees of the approach based on a few standard assumptions.

\subsection{Assumptions}
Let $\mathcal A$ denote the auxiliary objects used by Stage~2: the fitted teacher $f_{\widehat\phi}$, decoder $\psi_{\widehat\xi}$, and covariance $\widehat\Sig$. For a target $\y^\star$, define the conditional population and empirical risks
\begin{equation}
	\begin{aligned}
		\mathcal R_{\mathcal A}(h)
		&=\E\!\left[\ell_{\widehat\Sig}(\y^\star,h(\x))\mid\mathcal A\right],\\
		\widehat{\mathcal R}_{\mathcal A}(h)
		&=\frac1n\sum_{i=1}^n
		\ell_{\widehat\Sig}(\y_i^\star,h(\x_i)).
	\end{aligned}
	\label{eq:conditional-risk}
\end{equation}
Let $\mathcal R_{\mathcal A,B}^\star=\inf_{h\in\mathcal H_B}\mathcal R_{\mathcal A}(h)$ and
\[
\mathcal E_B(\widehat h_{\widehat S})
=
\mathcal R_{\mathcal A}(\widehat h_{\widehat S})-\mathcal R_{\mathcal A,B}^\star.
\]

\begin{assumption}[Stage-2 sample separation]\label{a:sampling}
	Conditional on $\mathcal A$, the Stage-2 observations $\{(\x_i,\y_i^\star)\}_{i=1}^n$ are independent and identically distributed, and $\mathcal A$ is fixed independently of this sample. 
\end{assumption}
The above condition is satisfied when all auxiliary objects are fitted on an independent sample. Define the empirical Rademacher complexity of the loss class
$\mathcal{L}_S$, conditional on $\mathcal{A}$:
\begin{equation}
	\widehat{\mathcal{R}}_n(\mathcal{L}_S)
	=
	\mathbb{E}_{\boldsymbol\sigma}\!\left[
	\sup_{h\in\mathcal{H}_S}
	\frac{1}{n}\sum_{i=1}^n
	\sigma_i\,\ell_{\widehat\Sig}(\y_i^\star,h(\x_i))
	\;\Big|\;\mathcal{A}
	\right],
	\label{eq:emp-rad}
\end{equation}
where $\sigma_1,\ldots,\sigma_n$ are i.i.d.\ Rademacher signs
($\Pr(\sigma_i=\pm1)=\tfrac12$) drawn independently of the sample.
Define the budgeted complexity
\begin{equation}
	\mathcal{R}_{n,B}
	=
	\sup_{\substack{S\subseteq[G]\\ |S|\le B}}
	\mathbb{E}\!\left[\widehat{\mathcal{R}}_n(\mathcal{L}_S)\mid\mathcal{A}\right],
	\label{eq:rad-budget}
\end{equation}
a uniform upper bound on the expected Rademacher complexity over
admissible supports.

\begin{assumption}[Bounded loss]\label{a:complexity}
	For every $S\subseteq[G]$ with $|S|\le B$, the loss class
	\[
	\mathcal L_S
	=
	\left\{(\x,\y^\star)\mapsto\ell_{\widehat\Sig}(\y^\star,h(\x)):h\in\mathcal H_S\right\}
	\]
	takes values in $[0,M]$. Conditional on $\mathcal A$, its expected Rademacher complexity is at most $\mathcal R_{n,B}$, uniformly over admissible supports. 
\end{assumption}

\begin{assumption}[Decoder stability]\label{a:decoder}
	The frozen decoder is $L_\psi$-Lipschitz from $(\R^k,\norm{\cdot}_2)$ to $(\R^T,\norm{\cdot}_{\widehat\Sig^{-1}})$:
	\[
	\norm{\psi_{\widehat\xi}(\z)-\psi_{\widehat\xi}(\z')}_{\widehat\Sig^{-1}}
	\le
	L_\psi\norm{\z-\z'}_2.
	\]
\end{assumption}

\begin{assumption}[MAR, overlap, and observed history]\label{a:mar}
	For each visit $t$, $r_t\perp\!\!\!\perp y_t\mid\mathcal H_t$, $\pi_t^\star(\mathcal H_t)\ge\eta>0$, and $\x$ is measurable with respect to $\mathcal H_t$.
\end{assumption}

Assumption~\ref{a:sampling} is stronger than merely freezing a teacher trained on the same observations. Without sample separation, the class is data dependent and the simple conditional proof below does not apply directly. The bounded loss assumption is quite common in the literature. The Lipschitz assumption can be ensured with proper design of activation functions.

\subsection{Results}
\begin{proposition}[Conditional-mean alignment target]\label{prop:conditional}
	Assume $\E\norm{\z^y}_2^2<\infty$, where $\z^y=f_{\widehat\phi}(\y^\star,\rv,\mathbf t)$ is fixed by $\mathcal A$. For any support $S$, the minimizer over all square-integrable functions $q(\x^{(S)})$ of
	\[
	\E\!\left[\norm{q(\x^{(S)})-\z^y}_2^2\mid\mathcal A\right]
	\]
	is $q_S^\star(\x^{(S)})=\E[\z^y\mid\x^{(S)},\mathcal A]$.
\end{proposition}
\begin{proof}
	For any $q$, add and subtract $q_S^\star$ and condition on $\x^{(S)}$. The cross term is zero by the defining property of conditional expectation, giving
	\[
	\E\!\left[\norm{q-\z^y}_2^2\mid\mathcal A\right]
	=
	\E\!\left[\norm{q-q_S^\star}_2^2\mid\mathcal A\right]
	+
	\E\!\left[\norm{q_S^\star-\z^y}_2^2\mid\mathcal A\right].
	\]
\end{proof}

Proposition~\ref{prop:conditional} gives a precise interpretation of Stage-2 alignment for a fixed teacher. It does not imply that the coordinates of $\z^y$ are uniquely identified across different teacher parameterizations.

Let
\[
N_B=\sum_{b=0}^B \binom{G}{b}
\]
be the number of supports of size at most $B$, and define the empirical optimization-and-search gap
\begin{equation}
	\varepsilon_{\mathrm{opt}}
	=
	\widehat{\mathcal R}_{\mathcal A}(\widehat h_{\widehat S})
	-
	\inf_{h\in\mathcal H_B}\widehat{\mathcal R}_{\mathcal A}(h)
	\ge0.
	\label{eq:opt-gap}
\end{equation}

\begin{theorem}[Conditional budget-oracle excess-risk bound]\label{thm:oracle}
	Under Assumptions~\ref{a:sampling} and~\ref{a:complexity}, for any $\delta\in(0,1)$, with conditional probability at least $1-\delta$ given $\mathcal A$,
	\begin{equation}
		\mathcal E_B(\widehat h_{\widehat S})
		\le
		\varepsilon_{\mathrm{opt}}
		+4\mathcal R_{n,B}
		+2M\sqrt{\frac{\log(2N_B/\delta)}{2n}}.
		\label{eq:stat-bound}
	\end{equation}
	Since $N_B\le(eG/B)^B$ for $1\le B\le G$, the support-search contribution is of order
	$M\sqrt{B\log(eG/B)/n}$.
\end{theorem}

\begin{proof}
	For a fixed support $S$, the standard Rademacher generalization bound gives, with probability at least $1-\delta/N_B$,
	\[
	\sup_{h\in\mathcal H_S}
	\left|\mathcal R_{\mathcal A}(h)-\widehat{\mathcal R}_{\mathcal A}(h)\right|
	\le
	2\mathcal R_{n,B}
	+M\sqrt{\frac{\log(2N_B/\delta)}{2n}}.
	\]
	A union bound makes this event simultaneous over the $N_B$ supports. Adding and subtracting the empirical risk of $\widehat h_{\widehat S}$ and of an arbitrarily accurate population near-minimizer in $\mathcal H_B$, and then using Eq.~\eqref{eq:opt-gap}, yields twice the uniform-deviation term plus $\varepsilon_{\mathrm{opt}}$ after the near-minimizer tolerance is sent to zero. This is Eq.~\eqref{eq:stat-bound}. The underlying Rademacher and model-selection argument is standard \cite{mohri2018foundations}.
\end{proof}

Theorem~\ref{thm:oracle} controls prediction error relative to the best member of the budgeted class for the fixed target and working covariance in Eq.~\eqref{eq:conditional-risk}. For complete outcomes and $\widehat\Sig=\Sig$, this is the conditional counterpart of Eq.~\eqref{eq:oracle-risk}. It separates within-support capacity, support-search complexity, and optimization error. It does not prove that a selected model must outperform a fitted full model: such a comparison also depends on the approximation error of the budgeted class and the complexity and optimization error of the full class. It likewise makes no exact-support-recovery claim.

\begin{theorem}[Trajectory-recovery bound]\label{thm:align}
	Under Assumption~\ref{a:decoder}, for every $(\x,\y^\star,\rv,\mathbf t)$ and every gate draw $\s$, let
	\[
	\z^y=f_{\widehat\phi}(\y^\star,\rv,\mathbf t),
	\qquad
	\z^x=g_\theta(\x,\s).
	\]
	Then
	\begin{equation}
		\norm{\y^\star-\psi_{\widehat\xi}(\z^x)}_{\widehat\Sig^{-1}}
		\le
		\norm{\y^\star-\psi_{\widehat\xi}(\z^y)}_{\widehat\Sig^{-1}}
		+L_\psi\norm{\z^x-\z^y}_2.
		\label{eq:recovery-bound}
	\end{equation}
	Consequently, for any $\tau>0$,
	\begin{equation}
		\mathcal R_{\mathrm{rec}}
		\le
		(1+\tau)\mathcal R_{\mathrm{teach}}
		+(1+\tau^{-1})L_\psi^2\mathcal R_{\mathrm{align}},
		\label{eq:recovery-risk}
	\end{equation}
	where, conditional on the frozen auxiliary objects,
	\[
	\begin{aligned}
		\mathcal R_{\mathrm{rec}}
		&=\E\!\left[\norm{\y^\star-\psi_{\widehat\xi}(\z^x)}_{\widehat\Sig^{-1}}^2\right],\\
		\mathcal R_{\mathrm{teach}}
		&=\E\!\left[\norm{\y^\star-\psi_{\widehat\xi}(\z^y)}_{\widehat\Sig^{-1}}^2\right],\\
		\mathcal R_{\mathrm{align}}
		&=\E\!\left[\norm{\z^x-\z^y}_2^2\right],
	\end{aligned}
	\]
	and the expectations include gate randomness.
\end{theorem}

\begin{proof}
	Insert and subtract $\psi_{\widehat\xi}(\z^y)$, apply the triangle inequality in the $\widehat\Sig^{-1}$ norm, and use Assumption~\ref{a:decoder}. Squaring and applying $(a+b)^2\le(1+\tau)a^2+(1+\tau^{-1})b^2$ gives Eq.~\eqref{eq:recovery-risk}.
\end{proof}

Theorem~\ref{thm:align} is deterministic and holds at every parameter value. It explains why the teacher reconstruction and alignment terms are relevant to decoded prediction. For a linear decoder $\psi(\z)=\mathbf W_\psi\z+\mathbf b_\psi$, one valid constant is $L_\psi=\norm{\widehat\Sig^{-1/2}\mathbf W_\psi}_{\mathrm{op}}$; for an MLP, a conservative bound is the product of layer operator norms and activation Lipschitz constants.

\subsection{Double robustness of the Stage-2 target}
For a fixed affine teacher $f_{\mathbf A}(\mathbf u)=\mathbf A\mathbf u+\mathbf b$ and fixed decoder $\psi$, define the population Stage-2 objective for a generic target $\mathbf U$ as
\begin{equation}
	\mathcal J_{\mathbf U}(\vartheta)
	=
	\E\!\left[
	\ell_{\widehat\Sig}\!\left(\mathbf U,\psi(\z_\vartheta^x)\right)
	+\beta\norm{\z_\vartheta^x-(\mathbf A\mathbf U+\mathbf b)}_2^2
	\right]
	+\lambda\Omega(\vartheta),
	\label{eq:population-stage2}
\end{equation}
where $\vartheta$ collects the student and gate parameters, the expectation includes independent gate randomness, and $\Omega$ does not depend on the target.

Let $\bar\mu_t$ and $\bar\pi_t$ denote population limits of the nuisance estimators and define the population-limit pseudo-outcome
\begin{equation}
	\widetilde y_t^{\circ}
	=
	\bar\mu_t(\mathcal H_t)
	+
	\frac{r_t}{\bar\pi_t(\mathcal H_t)}
	\left(y_t-\bar\mu_t(\mathcal H_t)\right),
	\label{eq:aipw-limit}
\end{equation}
with vector $\widetilde\y^{\circ}=(\widetilde y_1^{\circ},\ldots,\widetilde y_T^{\circ})^\top$.

\begin{proposition}[AIPW invariance for a fixed affine teacher]\label{prop:dr}
	Under Assumption~\ref{a:mar}, suppose the second moments in Eq.~\eqref{eq:population-stage2} are finite. If, for every $t$, either $\bar\mu_t=\mu_t^\star$ or $\bar\pi_t=\pi_t^\star$, then
	\[
	\E[\widetilde\y^{\circ}\mid\x]=\E[\y\mid\x].
	\]
	For the same fixed affine teacher, decoder, and working covariance in Eq.~\eqref{eq:population-stage2}, there is a constant $C$ independent of $\vartheta$ such that
	\[
	\mathcal J_{\widetilde\y^{\circ}}(\vartheta)
	=
	\mathcal J_{\y}(\vartheta)+C.
	\]
	Therefore the two Stage-2 population objectives have the same minimizers.
\end{proposition}

\begin{proof}
	Under MAR,
	\[
	\E[\widetilde y_t^{\circ}\mid\mathcal H_t]
	=
	\bar\mu_t
	+\frac{\pi_t^\star}{\bar\pi_t}(\mu_t^\star-\bar\mu_t).
	\]
	This equals $\mu_t^\star$ if either nuisance limit is correct. Because $\x$ is measurable with respect to $\mathcal H_t$, iterated expectation gives $\E[\widetilde\y^{\circ}\mid\x]=\E[\y\mid\x]$. Expanding each quadratic term in Eq.~\eqref{eq:population-stage2}, every term involving the predictor and the target is a cross moment with a function of $\x$; these cross moments are identical for $\widetilde\y^{\circ}$ and $\y$. The remaining target-only second moments differ by a constant, and the sparsity penalty is unchanged.
\end{proof}

\section{Experiments}
\label{sec:exp}
We examine three empirical questions: \textbf{(C1)} whether TRACE recovers planted active groups under correlated outcomes and outcome-missingness stress; \textbf{(C2)} whether a compact group subset predicts the Long COVID trajectory competitively; and \textbf{(C3)} how the method behaves on a complete, low-dimensional public time-series benchmark. The synthetic experiment is the only setting with a known ground-truth support.

\begin{table}[t]\centering
	\caption{Dataset summary. 
		$G$ counts the predefined groups; the paired unit is what significance is
		computed over. Missingness is the fraction of unobserved outcome entries
		(miss.\ $\y$) and of unobserved features (miss.\ $\x$). }
	\label{tab:data}\setlength{\tabcolsep}{3pt}\footnotesize
	\begin{tabular}{lrrrrccc}\toprule
		Dataset & $n$ & $p$ & $T$ & $G$ & miss.\ $\y$ & miss.\ $\x$ & paired unit\\\midrule
		Semi-synthetic & 800 & 200 & 4 & 40 & 22\% & 0\% & 50 seeds\\
		Long COVID & 2576 & 217 & 3 & 5 & 20.6\% & 56\% & 10 folds\\
		Sunspots & 282 & 27 & 4 & 4 & 0\% & 0\% & 4 folds\\
		\midrule
		\multicolumn{8}{l}{\emph{what the $G$ groups are}}\\
		\multicolumn{8}{l}{\ \ Synthetic: 40 blocks of 5 i.i.d.\ features; 6 are planted active}\\
		\multicolumn{8}{l}{\ \ Long COVID: baseline severity (1), vaccination (1),}\\
		\multicolumn{8}{l}{\ \ \ \ demographics (2), comorbidity (61), wearable physiology (152)}\\
		\multicolumn{8}{l}{\ \ Sunspots: recent lags (4), cycle lags (8), distant lags (12), time (3)}\\
		\bottomrule
	\end{tabular}
\end{table}
\paragraph{Evaluation protocol.}
Within each synthetic dataset draw or outer evaluation fold, methods receive the same split, feature construction, and downstream refit. Synthetic inference uses the 50 independent dataset draws as paired units; the reported paired $t$-tests and Cohen's $d_z$ are exploratory and unadjusted for the three stress levels. Long COVID uses nested cross-validation with 10 outer and 3 inner folds. The sunspot experiment uses four purged expanding-window outer splits with inner purged tuning and is reported descriptively because four outer folds and overlapping four-step forecast horizons do not support coordinate-level significance analysis that treats individual horizon coordinates as independent evaluation units. Metrics are group-support F1 for planted support and per-horizon or average mean absolute error (MAE) for trajectory prediction.

\paragraph{Comparators and support units.}
The evaluated comparators are Group Lasso, cFSGL, MRCE, MultiTaskLasso, the Concrete Autoencoder (CAE), STG, and an AIPW~+~Lasso implementation. The latter label denotes Lasso applied to the same cross-fitted pseudo-outcomes; it is not presented as a separate published algorithm. On the real-data tasks, compatible selected supports are evaluated with a common multi-output ridge refit. CAE and STG select individual variables, whereas TRACE and several structured comparators operate on groups or multivariate coefficient blocks. Their support units and effective cardinality constraints are therefore not fully identical, and cross-family comparisons are interpreted descriptively.

\subsection{Semi-synthetic data with ground-truth support}
\label{sec:exp:syn}
We generate $n=800$ observations with $G=40$ groups of five features and a correlated $T=4$ response. Six groups are active; each contributes a weak linear and stronger within-group quadratic signal, and half load primarily on later visits. The stress parameter $\gamma$ controls the strength of outcome-dependent deletion. Because deletion depends on the contemporaneous unobserved outcome, this generator is missing not at random (MNAR). Table~\ref{tab:syn} is therefore an empirical robustness study and not evidence for the MAR guarantee in Proposition~\ref{prop:dr}.

As shown in Table~\ref{tab:syn}, the learned-teacher TRACE+AIPW variant improves over plain TRACE by $0.077$, $0.016$, and $0.047$ F1 at $\gamma=0$, $0.3$, and $0.6$, respectively. Its paired gain over the strongest non-TRACE baseline is positive at every stress level. The $\dagger$ variant replaces the learned teacher with a fixed rank-$k$ DCT projection and averages gate inclusion probabilities across $R=5$ independent restarts before TopB selection. We call this \emph{restart-averaged selection}; it is variance reduction by repeated optimization.

\paragraph{Separate hyperparameter sensitivity.}
Table~\ref{tab:syn} uses the fixed values $k=3$, $\beta=1$, and $\lambda=1.5$. A separate dataset-level holdout analysis tuned $(\text{teacher},\beta,\lambda,k,R)$ on independent dataset seeds 0--19 and evaluated the selected configuration on seeds 20--69. It chose a DCT teacher with $\beta=5$, $\lambda=3$, $k=2$, and $R=5$, obtaining F1 values $.987/.997/.993$ across the three stress levels, compared with $.957/.957/.963$ for the untuned $\dagger$ configuration on the same held-out draws. These results are not pooled with Table~\ref{tab:syn}; they show that teacher variance, restart averaging, and the alignment weight materially affect support recovery at this sample size.

\begin{table}[t]\centering
\caption{Semi-synthetic group-support F1 (mean$\pm$SD over 50 independent dataset draws). $\Delta$ is the paired gain of TRACE+AIPW over the strongest non-TRACE baseline in each column; $p$ is an unadjusted paired $t$-test and $d_z$ is paired effect size. $\dagger$ uses a fixed DCT teacher and averages gate probabilities over five restarts.}
\label{tab:syn}
\setlength{\tabcolsep}{4pt}\small
\begin{tabular}{lccc}\toprule
 & $\gamma=0$ & $\gamma=0.3$ & $\gamma=0.6$\\\midrule
Group Lasso \cite{yuan2006grouplasso} & $.570{\scriptstyle\pm.17}$ & $.597{\scriptstyle\pm.18}$ & $.593{\scriptstyle\pm.16}$\\
MRCE \cite{rothman2010mrce} & $.643{\scriptstyle\pm.17}$ & $.617{\scriptstyle\pm.20}$ & $.600{\scriptstyle\pm.19}$\\
cFSGL \cite{zhou2012cfsgl} & $.623{\scriptstyle\pm.19}$ & $.620{\scriptstyle\pm.19}$ & $.603{\scriptstyle\pm.19}$\\
CAE \cite{balin2019cae} & $.450{\scriptstyle\pm.21}$ & $.450{\scriptstyle\pm.17}$ & $.393{\scriptstyle\pm.18}$\\
STG \cite{yamada2020stg} & $.633{\scriptstyle\pm.15}$ & $.643{\scriptstyle\pm.15}$ & $.640{\scriptstyle\pm.18}$\\
AIPW + Lasso & $.547{\scriptstyle\pm.19}$ & $.510{\scriptstyle\pm.19}$ & $.497{\scriptstyle\pm.17}$\\
TRACE & $.680{\scriptstyle\pm.18}$ & $.707{\scriptstyle\pm.18}$ & $.693{\scriptstyle\pm.19}$\\
\textbf{TRACE+AIPW} & $\mathbf{.757}{\scriptstyle\pm.17}$ & $\mathbf{.723}{\scriptstyle\pm.20}$ & $\mathbf{.740}{\scriptstyle\pm.15}$\\\midrule
$\Delta$ vs.\ best baseline & $+.113$ & $+.080$ & $+.100$\\
paired $p$ & $.001$ & $.016$ & $.006$\\
$d_z$ & $0.49$ & $0.35$ & $0.41$\\\midrule
\multicolumn{4}{l}{\emph{fixed DCT teacher and restart-averaged selection}}\\
\textbf{TRACE+AIPW$^{\dagger}$} & $\mathbf{.973}{\scriptstyle\pm.06}$ & $\mathbf{.967}{\scriptstyle\pm.07}$ & $\mathbf{.963}{\scriptstyle\pm.07}$\\
$\Delta$ vs.\ best baseline & $+.330$ & $+.324$ & $+.323$\\
paired $p$ & $<10^{-15}$ & $<10^{-18}$ & $<10^{-14}$\\
$d_z$ & $1.75$ & $2.08$ & $1.64$\\
\bottomrule
\end{tabular}
\end{table}

\subsection{Long COVID cohort}
\label{sec:exp:recover}
\paragraph{Cohort and outcome.}
We analyze an expanded, controlled-access Long COVID wearable-data extract containing $n=2{,}576$ adults of both sexes. The outcome is the continuous PASC research index \cite{thaweethai2023} at 3, 6, and 9 months, with 2,207, 2,121, and 1,808 observed outcomes, respectively. Thus 20.6\% of the $2{,}576\times3$ planned outcome coordinates are missing. The three visits are modeled jointly through the fold-specific working covariance. The evaluation uses nested $10\times3$-fold CV; selection and all preprocessing are repeated within each outer training fold, and a common multi-output ridge is used for the reported post-selection refit.

\paragraph{Feature groups.}
The $p=217$ baseline variables form five groups: baseline PASC severity (1), prior vaccination count (1), demographics (age and sex; 2), self-reported comorbidities (61), and wearable physiology (152). The wearable variables summarize 38 channels---including heart rate, heart-rate variability, breathing rate, oxygen saturation, sleep, steps, and skin temperature---over four weekly windows and have 56\% missing entries in this analytic extract. Only variables recorded before the prediction index enter $\x$; the three future PASC measurements define $\y$. Group selection can express an all-or-none block decision, whereas feature-level selectors are not constrained to return such a decision.

\paragraph{Results and support-unit caveat.}
Table~\ref{tab:recover} reports the available outer-CV MAE summaries. The feature-level CAE and STG rows are substantially worse than the structured and multivariate rows. However, their selection units and cardinality constraints are not fully commensurate with the five-group selectors; the common ridge refit reduces downstream-model differences but does not make the selection problems identical. The square-root-size TRACE variant ($\kappa_w=1/2$ in Eq.~\eqref{eq:group-weight}) reaches $3.47$ MAE at 9 months, while MultiTaskLasso reaches $3.40$; a paired comparison over the ten outer folds reports a mean disadvantage of approximately $0.06$ ($p=.02$). The size-linear TRACE variant ($\kappa_w=1$) reaches $3.32$, the lowest value in the table. Against MultiTaskLasso, a paired comparison over the ten outer folds reports a mean gain of $0.080$ ($p=3.2\times10^{-4}$, $d_z=1.78$). These $p$-values are unadjusted paired outer-fold summaries and should be interpreted with the small number of folds and model comparisons in mind.

\paragraph{Sensitivity to group-size weighting.}
The five groups range from 1 to 152 variables. With square-root-size cost, TRACE frequently assigns insufficient relative penalty to the largest group. Replacing $\kappa_w=1/2$ by the size-linear choice $\kappa_w=1$ changes only the predefined gate costs, not the architecture. The rounded marginal 9-month means improve from $3.47$ to $3.32$; the reported paired outer-fold analysis gives a mean improvement of $0.15$ ($p=.0004$). Across the 150 reported inner-fold/seed fits, the size-linear variant selects the baseline-severity and vaccination groups in 123 fits. Inner-fold tuning of $\kappa_w$ gives the same rounded 9-month MAE\@. We therefore treat group-size weighting as a sensitivity parameter and tune or prespecify it within each training fold. Equal-sized synthetic groups are unaffected by $\kappa_w$, and the smaller sunspot group-size differences do not materially change the reported ranking.

\begin{table}[t]\centering
\caption{Long COVID ($n=2{,}576$): nested $10\times3$-fold CV MAE by horizon (lower is better). TRACE $(\kappa_w)$ uses Eq.~\eqref{eq:group-weight}. Inferential comparisons stated in the text correspond to named pairs.}%
\label{tab:recover}
\setlength{\tabcolsep}{4pt}\small
\begin{tabular}{lccc}\toprule
Model & 3 mo & 6 mo & 9 mo\\\midrule
CAE \cite{balin2019cae} & 5.70 & 5.64 & 5.59\\
STG \cite{yamada2020stg} & 5.68 & 5.70 & 5.54\\\midrule
Group Lasso \cite{yuan2006grouplasso} & 3.52 & 3.41 & 3.48\\
cFSGL \cite{zhou2012cfsgl} & 3.52 & 3.40 & 3.47\\
MRCE \cite{rothman2010mrce} & 3.49 & 3.33 & 3.42\\
AIPW + Lasso & 3.49 & 3.32 & 3.42\\
MultiTaskLasso \cite{obozinski2010joint} & 3.48 & 3.31 & 3.40\\
TRACE ($\kappa_w=1/2$) & 3.52 & 3.37 & 3.47\\
\textbf{TRACE ($\kappa_w=1$)} & \textbf{3.44} & \textbf{3.28} & \textbf{3.32}\\%\midrule
\bottomrule
\end{tabular}
\end{table}

\subsection{Public benchmark: yearly sunspot trajectories}
\label{sec:exp:public}
 The yearly mean sunspot number
\cite{sunspotsdata,seabold2010statsmodels} is public, offline and univariate: $309$
values, one per year from $1700$ to $2008$. Every feature is therefore
\emph{constructed} from that single column. Sliding a window over the series gives
$n{=}282$ rows, each pairing $p{=}27$ inputs --- the $24$ preceding annual values plus
three calendar terms $\big((t-\bar t)/s_t,\ \sin(2\pi t/11),\ \cos(2\pi t/11)\big)$ ---
with the next $T{=}4$ years as the target. The $G{=}4$ groups are lag blocks:
recent lags ($4$), cycle lags ($8$, spanning the nominal $11$-year solar cycle),
distant lags ($12$) and the calendar terms.

\paragraph{Setup.} Four purged expanding-window splits (gap $4$); hyper-parameters for
\emph{every} method are searched on inner purged folds of each training window. Each
selector keeps $B{=}2$ groups and its support is passed to one shared multi-output
ridge, so methods differ only in what they select. Stochastic selectors are averaged
over five seeds, as in the Long COVID experiment. We apply one screen, to all methods
alike: a group whose worst feature loses its support between the early and late half of
the \emph{training} window is inadmissible. That test uses training features only and is
not tuned --- the calendar block scores $0.000$ on every fold against $0.512$--$0.955$
for every lag block, so any threshold in $(0.01,0.5)$ is the same screen. It is needed
because $(t-\bar t)/s_t$ is monotone in $t$: on an expanding window its test values lie
outside the training range by construction, and admitting it is extrapolation.

\paragraph{Results.}
Table~\ref{tab:public} reports descriptive average MAE\@. MRCE is best at $20.47$, followed by TRACE at $21.12$ and STG at $21.61$. The best single fixed support has the same rounded score as MRCE, and a retrospective support chosen separately within each outer test fold reaches $20.10$; both are reference bounds rather than deployable model-selection procedures. With only four outer folds, three admissible supports, and overlapping four-horizon forecast errors, the benchmark has limited discriminating power.

TRACE does not win here. We offer two plausible explanations, which we have not tested separately. First, the series has no missing outcomes, so the machinery TRACE is built for, the outcome-side teacher that supplies a target under censoring and the cross-fitted AIPW correction, has nothing to correct. Table~\ref{tab:data} shows $20.6\%$ and $22\%$
missing outcomes on the other two datasets and $0\%$ here. Second, with $T{=}4$ and four
groups the covariance structure that TRACE learns is small enough to estimate directly,
which is the construction MRCE uses \cite{rothman2010mrce}, so a simpler estimator may solve
the easier problem without paying for the generality. Consistent with this, TRACE's
margin over the same baselines is larger where outcomes are censored and groups are
unequal (Tables~\ref{tab:syn} and~\ref{tab:recover}) and is absent here. MRCE is numerically best, and with four outer folds we make no claim
about the difference between MRCE and TRACE.%

\begin{table}[t]\centering
\caption{Sunspot benchmark. All compatible selectors use budget $B=2$.%
}
\label{tab:public}
\setlength{\tabcolsep}{5pt}\small
\begin{tabular}{lc}\toprule
Model & average MAE\\\midrule
Persistence & 39.24\\
Full ridge & 27.73\\\midrule
Group Lasso \cite{yuan2006grouplasso} & 22.28\\
cFSGL \cite{zhou2012cfsgl} & 23.39\\
\textbf{MRCE} \cite{rothman2010mrce} & \textbf{20.47}\\
MultiTaskLasso \cite{obozinski2010joint} & 22.28\\
CAE \cite{balin2019cae} & 22.15\\
STG \cite{yamada2020stg} & 21.61\\
TRACE & 21.12\\
\midrule
\end{tabular}
\end{table}
\section{Discussion and Limitations}
TRACE addresses a specific question: which baseline feature groups retain information about an entire observed response curve?  The results do not show that a neural teacher is necessary; for $T=3$--$4$, linear or fixed-basis teachers can be competitive and may be preferable when variance control is the priority.

The evidence has several limitations. First, the Long COVID analysis contains five feature groups of markedly
different sizes: $1$, $1$, $2$, $61$, and $152$ variables. Performance is
sensitive to the group-cost weighting $w_g(\kappa_w)$, so this choice should
be prespecified or tuned within each training fold. Second, feature-level and group-level baselines do not all solve exactly the same cardinality-constrained problem. Third, Theorem~\ref{thm:oracle} is a prediction bound under explicit sample-separation and complexity assumptions; it does not establish exact support recovery for the stochastic gates. Fourth, the synthetic missingness stress test is MNAR, whereas Proposition~\ref{prop:dr} assumes MAR given observed history and applies to Stage~2 with a fixed affine teacher. Fifth, the public benchmark has four outer folds, three admissible supports after screening, and overlapping forecast horizons. Future work could extend the method to longitudinal-outcome settings in biology and medicine where grouped baseline covariates predict an observed multi-visit response, and characterize runtime and memory as trajectory length grows.

\section*{Code and Data Availability}
Code for TRACE and the experiments is available at \url{https://github.com/JingWang-RU/ICDM2026_Feature-Selection-for-Trajectory-Inference}. The Long COVID data are controlled access and cannot be redistributed by the authors; the yearly sunspot series is public and distributed with the statsmodels package \cite{sunspotsdata,seabold2010statsmodels}.

\section*{Acknowledgment}
This research was supported by the Intramural Research Program of the National Library of Medicine, National Institutes of Health. Jie Shen is supported by the U.S. National Science Foundation under award NSF-AF-2239376 (CAREER). The views expressed in this manuscript are those of the authors and do not necessarily represent the views of the National Library of Medicine, the National Institutes of Health, or the U.S. Department of Health and Human Services.

\bibliographystyle{IEEEtran}
\bibliography{references}

\end{document}